\documentclass[10pt,twocolumn,letterpaper]{article}

\usepackage[pagenumbers]{cvpr} % arXiv version (branch arxiv)

\usepackage{booktabs}
\usepackage{colortbl}
\definecolor{tabblue}{HTML}{EEF4FC}
\definecolor{tabred}{HTML}{FBEFF1}
\usepackage{placeins}
\usepackage{pifont}
\newcommand{\cmark}{\ding{51}}
\newcommand{\xmark}{\ding{55}}
\newcommand{\best}[1]{\textbf{#1}}
\newcommand{\second}[1]{\underline{#1}}

\newif\ifdraftdata
\draftdatatrue

\newif\ifappsection
\appsectionfalse

\definecolor{cvprblue}{rgb}{0.21,0.49,0.74}
\definecolor{loophraccent}{HTML}{8B1E2D}
\definecolor{m1}{HTML}{3B82C4}
\definecolor{m2}{HTML}{3F9B4B}
\definecolor{m3}{HTML}{E58A1F}
\definecolor{m4}{HTML}{7B57B5}
\usepackage[pagebackref,breaklinks,colorlinks,allcolors=cvprblue]{hyperref}

\def\confName{CVPR}
\def\confYear{2027}

\title{\texorpdfstring{\raisebox{-1.8pt}{\includegraphics[height=12.5pt]{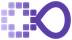}}\hspace{0.22em}Loop\textcolor{loophraccent}{HR}}{LoopHR}: Efficient High-Resolution Image Generation \\ via Detail-Aware Loop Allocation}

\author{
Chao Liu$^{1,4*}$ \quad Yinhan Zhang$^{2,4*}$ \quad Yi He$^{1}$ \quad Yue Ma$^{2\dagger}$ \quad Anyi Rao$^{2\ddagger}$ \quad Yeying Jin$^{3,4\ddagger}$\\[0.25em]
{\normalsize $^{1}$Tsinghua University \quad $^{2}$The Hong Kong University of Science and Technology}\\
{\normalsize $^{3}$National University of Singapore \quad $^{4}$Tencent}\\[0.15em]
{\small $^{*}$Equal contribution \quad $^{\dagger}$Project leader \quad $^{\ddagger}$Corresponding authors}\\[0.15em]
{\small Project Page: \url{https://loophr.github.io}}
}

\begin{document}
\twocolumn[{%
\renewcommand\twocolumn[1][]{#1}%
\maketitle
\vspace{-2.4em}
\begin{center}
\centering
\includegraphics[width=0.96\textwidth]{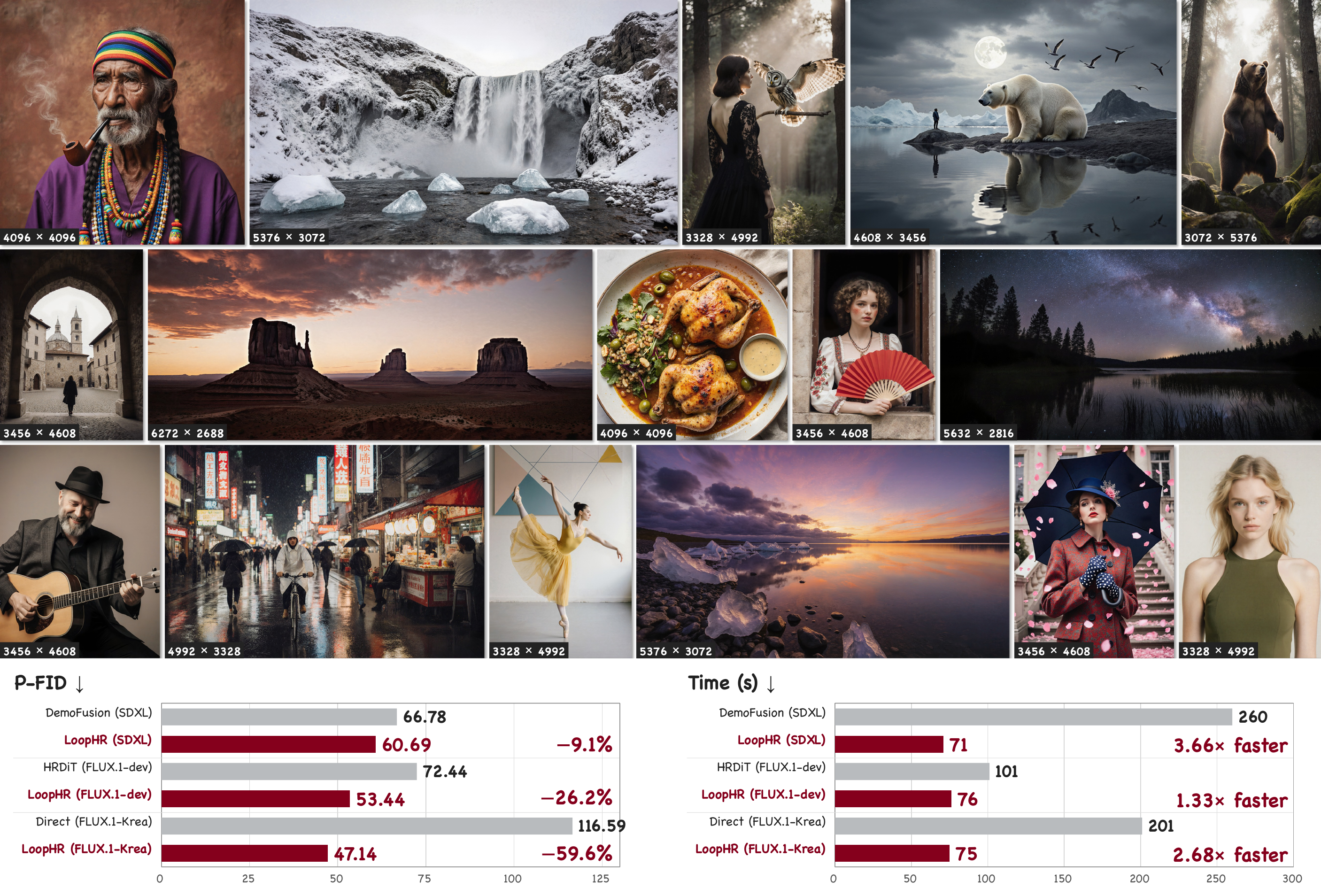}
\captionof{figure}{\textbf{Showcase of LoopHR.} Given only a text prompt, LoopHR generates images up to 4K with a frozen Looped-DiT whose every network call stays at the native $512^2$ resolution, without any training. \textbf{Top:} results at several sizes and aspect ratios on the FLUX.1-Krea base model (labels give pixels). \textbf{Bottom:} Patch-FID (lower is better) and time at 4K against the baselines on the same base models.}
\label{fig:teaser}
\end{center}
\vspace{0.2em}
}]
\begin{abstract}
High-resolution text-to-image generation aims to synthesize images far beyond the training resolution of a diffusion model from a text prompt alone.
Existing training-free methods either run a large backbone on the whole canvas, which leaves its trained token grid and pays quadratic attention at the target size, or fuse predictions over native-resolution windows.
The latter keeps every call native, yet suffers from \emph{layout inconsistency}, because each window sees only its own crop, and \emph{content-blind computation}, because a clear sky and dense texture receive the same network depth.
We observe that a higher resolution mostly adds detail to a fixed layout, and that a lower-resolution image already shows where this detail is needed, which suits a looped transformer: its shared blocks can run a different number of times per window, and extra loops refine texture rather than layout.
We thus present LoopHR, a training-free sampler that generates high-resolution images with a compact frozen Looped-DiT, keeping every network call at its native resolution.
To resolve layout inconsistency, a time-aligned reference trajectory supplies a shared composition through a resolution cascade, and decaying low-pass guidance holds the windows to it early in sampling while leaving the high frequencies free later.
To resolve content-blind computation, detail-aware loop allocation lets flat windows follow the reference and gives the full depth only to windows whose loops have not converged.
On Aesthetic-4K, LoopHR achieves a lower Patch-FID at 4K than training-free methods built on FLUX and SDXL backbones over ten times larger, while running faster with less memory.
\end{abstract}
    
% Introduction (2026-11-12, rewritten with the paper-writing skill; V4 loop allocation).
% Named problems: "layout inconsistency" and "content-blind computation" (facts.md, Story).
% Numbers behind the claims live in the experiments / analysis:
% Fig. task = paper/figtools/01_intro/taskstats/taskstats_fig.py (= cases/krea_D; (b),(c) on the 195 real images);
% loop-depth observation = fig:depth (sec:exp:ablation); allocation result = "w/o adaptive depth" row of tab:abl.

\section{Introduction}
\label{sec:intro}

High-resolution text-to-image generation aims to synthesize, from a text prompt alone, images several times larger than the resolution at which diffusion models are trained~\cite{rombach2022ldm,podell2023sdxl,esser2024sd3,flux2024}.
Such images serve print, large displays and professional post-production, where a single coherent scene must carry fine detail down to individual pixels.

Existing approaches fall into two paradigms.
Training-based methods continue training at the target resolution~\cite{zhang2025diffusion4k,ye2025ultraflux,xie2025sana}; they need scarce high-resolution data and a computation that grows with the pixel count.
Training-free methods reuse a pretrained model, either by running it on the large canvas with enlarged receptive fields or extrapolated positional encodings~\cite{he2024scalecrafter,issachar2025dype,bu2025hiflow}, or by fusing its predictions on native-resolution windows~\cite{bartal2023multidiffusion,du2024demofusion}.
The first family takes the network beyond its trained token grid and pays the quadratic attention of a large backbone on the whole canvas.
The second keeps every call native, yet a window sees only its own crop: overlapping windows are made to agree on their borders but nothing ties them to one scene, so the same content repeats across the canvas and the global composition breaks, a failure we call \emph{layout inconsistency}.
Both families, moreover, apply the same network depth to every region, whether it holds a clear sky or a mountain ridge.

\begin{figure}[t]
\centering
\includegraphics[width=\columnwidth]{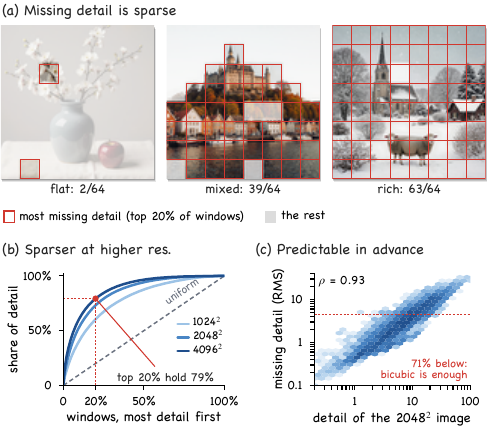}
\caption{\textbf{Motivation: the detail added by a higher resolution is sparse and predictable.}
Missing detail is the residual between an image and the bicubic upsampling of its half-resolution version.
\textbf{(a)}~Three 4K outputs of LoopHR; red frames: the $20\%$ of windows with the most missing detail.
\textbf{(b)}~On real images, the share held by the richest windows grows with the resolution (dashed: equal share).
\textbf{(c)}~Missing detail at 4K against the high-frequency energy of the half-resolution image under the same window (dashed: bicubic upsampling).}
\label{fig:task}
\end{figure}

Given a lower-resolution composition, a higher resolution mainly adds detail rather than a new layout, and this detail is unevenly distributed: a flat image needs almost none, a rich one nearly everywhere (\cref{fig:task}a).
On real high-resolution images, the detail concentrates in a shrinking fraction of the canvas as the resolution grows (\cref{fig:task}b), and the high-frequency content of the lower-resolution image predicts, window by window, how much the next resolution adds (\cref{fig:task}c).
A fixed depth therefore spends a growing share of its computation where nothing is missing, a problem we call \emph{content-blind computation}.
This raises a question: can a pretrained model keep one layout across native-resolution windows and spend its depth only where detail is missing, without changing its weights?

Looped transformers make depth an inference-time choice.
Looped-DiT~\cite{loopeddit} applies a group of shared-weight blocks repeatedly, and deep supervision makes the prediction after every loop usable, so each window can run its own number of loops.
We observe that, on a high-resolution canvas, additional loops sharpen texture while leaving the layout unchanged (\cref{fig:depth}).
Loop depth thus controls how much detail a window receives, and the reference indicates where it is needed.

Building on these observations, we present \textbf{LoopHR}, a training-free sampler that generates high-resolution images with a compact frozen Looped-DiT, keeping every network call at its native resolution.
To resolve layout inconsistency, a \emph{time-aligned reference trajectory} carries the composition through a cascade that doubles the resolution at each stage, and \emph{window sampling} fuses the predictions of overlapping native windows before a single Euler step on the canvas.
\emph{Decaying low-pass guidance} then pulls the low frequencies of the fused prediction toward the reference early in sampling and relaxes this constraint later, so that the windows inherit the layout but still draw new texture.
To resolve content-blind computation, \emph{detail-aware loop allocation} lets windows that are flat in the reference follow it, and gives the full depth only to the windows whose loops have not converged.

On Aesthetic-4K~\cite{zhang2025diffusion4k}, LoopHR with Looped-DiT alone reaches a lower Patch-FID at the highest resolution than all compared methods, including models trained at that resolution, while being faster and lighter than every training-free method (\cref{fig:teaser}).
It improves further on the reference of a larger base model.
In summary, our contributions are as follows:
\begin{itemize}
    \item We present LoopHR, a training-free sampler that runs a compact frozen Looped-DiT at its native resolution and spends extra loops only where detail is missing.
    \item Technically, we introduce a time-aligned reference trajectory with low-pass guidance and detail-aware loop allocation, which respectively resolve layout inconsistency and content-blind computation.
    \item Experiments on Aesthetic-4K show that LoopHR outperforms training-free methods with far larger backbones in Patch-FID at 4K, runtime and memory.
\end{itemize}

\section{Related Work}
\label{sec:related}

\paragraph{High-resolution image synthesis.}
Latent diffusion models reduce the cost of high-resolution synthesis by denoising compressed representations~\cite{rombach2022ldm,podell2023sdxl}. Recent systems extend native generation to 4K through high-resolution data and fine-tuning, stronger latent compression, or changes to the architecture and training schedule~\cite{zhang2025diffusion4k,xie2025sana,ye2025ultraflux,yu2025urae}, and pixel-space models use hierarchical or multiscale architectures to generate directly at higher resolutions~\cite{chen2025pixelflow,yu2026pixeldit,chen2026dip,ma2026deco}. Beyond static images, diffusion and hierarchical generative paradigms have also been extended to controllable and streaming video synthesis and editing~\cite{ma2024followpose,ma2025followyourmotion,wang2026liveedit,ma2026livelight,zhang2026zo3t,zhang2026kvpo,zhang2025mind}, portrait and motion generation~\cite{xu2025hunyuanportrait,xu2024mambatalk}, and long-horizon 3D reconstruction~\cite{xu2026hip3r}. In contrast, LoopHR needs neither high-resolution training data nor fine-tuning, and its network never runs beyond its native resolution.

\paragraph{Training-free resolution extrapolation.}
Training-free methods reuse a pretrained denoiser at a resolution it was not trained for. Whole-canvas methods enlarge the convolutional receptive field~\cite{he2024scalecrafter,huang2024fouriscale}, rescale positional embeddings or attention~\cite{issachar2025dype,koh2026scalediff,ma2026resdit,xue2026hrdit,zhao2025ultraimage,liu2026tide}, or guide high-resolution sampling with a low-resolution flow~\cite{du2024imax,bu2025hiflow}; they take the network beyond its trained token grid and pay quadratic attention on the full canvas. Window-fusion methods instead merge local denoising predictions on a shared canvas~\cite{bartal2023multidiffusion,jimenez2023mixture,li2026semantic}, and later work adds progressive sampling, low-resolution references, frequency-domain guidance, patch-specific prompts or few-step denoising~\cite{du2024demofusion,qiu2025freescale,shi2025resmaster,kim2025diffusehigh,vontobel2025hiwave,lai2026pixelrush}. Related ideas of signal decomposition and structured dual-branch correlation modeling have likewise proved effective in sequential domains such as multivariate time-series forecasting~\cite{qiu2025duet,qiu2025DBLoss,qiu2026dag}. Yet windows are tied together only where they overlap, so content repeats across the canvas, and all of them spend the same depth on every region, even when few-step variants shorten the schedule. Unlike them, LoopHR fuses native windows under a time-aligned reference that fixes only the low frequencies, so that the windows share one layout but draw their own texture, and it sets the depth of each window from its content.

\paragraph{Looped transformers and adaptive computation.}
Adaptive computation learns how much computation each input receives. Adaptive computation time~\cite{graves2016act} learns a halting score that sets the number of recurrent steps, Universal Transformers~\cite{dehghani2019universal} apply it to a recurrently applied block at every position, and spatially adaptive computation time~\cite{figurnov2017sact} learns a halting map over the positions of a residual network. Mixture-of-Depths~\cite{raposo2024mod} routes tokens past transformer blocks, early-exit diffusion models stop the denoiser at an intermediate layer~\cite{tang2023adadiff}, and recent efficient diffusion frameworks further cut inference cost via learnable decomposed feature caching~\cite{liu2026linca} or adaptive spatiotemporal token selection for dynamic-resolution generation~\cite{qin2026avits}. All of them train the halting or routing signal together with the network, at the resolution it was trained for. Looped-DiT~\cite{loopeddit} brings weight-shared loops to pixel-space, text-conditioned diffusion: a group of middle blocks with shared weights is applied $L$ times to the same tokens, and deep supervision trains the clean-image prediction after every loop. The state after $r<L$ loops is therefore already a usable, if less refined, estimate, and the number of loops is a single setting chosen at inference. In contrast, LoopHR trains nothing: it sets the depth of each window of a frozen Looped-DiT from a lower-resolution reference and from the convergence of the loops themselves, on a canvas far larger than the one the model was trained on.

\begin{figure*}[t]
\centering
\includegraphics[width=\textwidth]{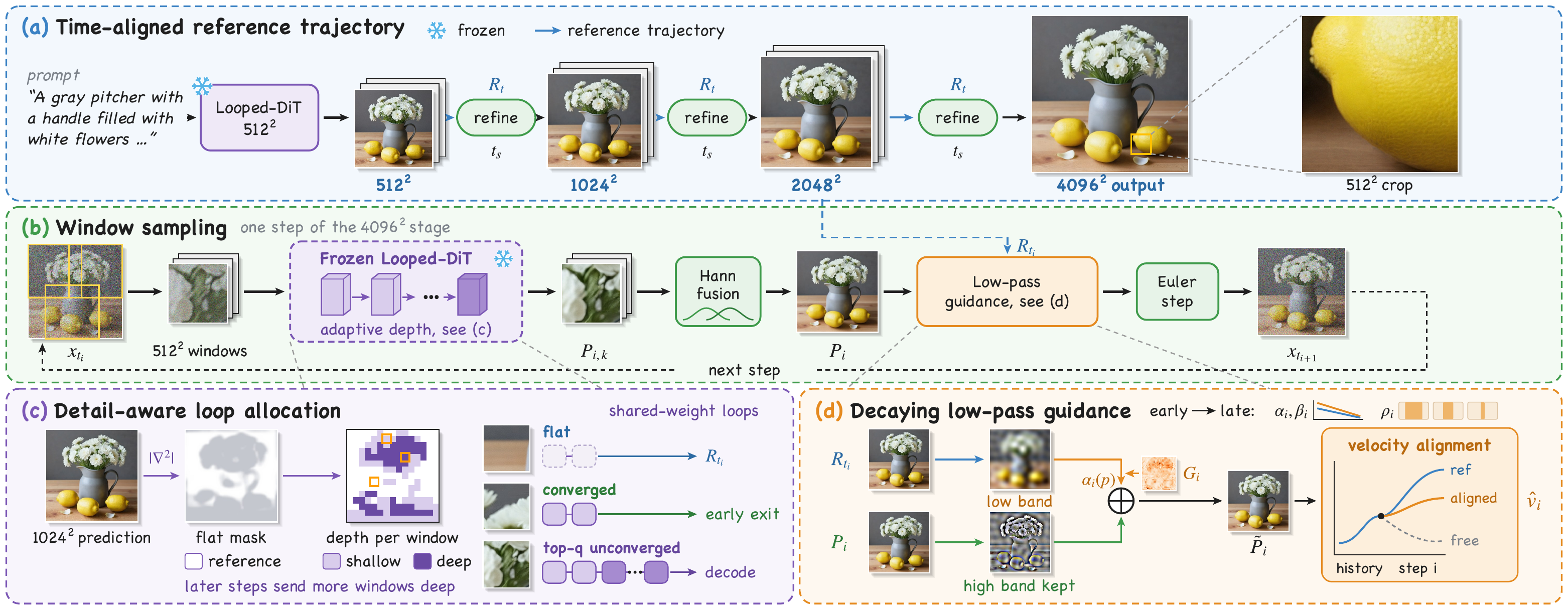}
\caption{\textbf{Overview of LoopHR.} \textbf{(a)}~\textcolor{m1}{Time-aligned reference trajectory}: a cascade doubles the resolution at each stage; the clean predictions stored at every step initialize the next stage and guide it at the same time step. \textbf{(b)}~\textcolor{m2}{Window sampling}: a frozen Looped-DiT predicts overlapping native windows, which are fused before one Euler step on the canvas. \textbf{(c)}~\textcolor{m4}{Detail-aware loop allocation}: flat windows take the reference, and only the least converged windows continue to full depth. \textbf{(d)}~\textcolor{m3}{Decaying low-pass guidance}: the low band of the fused prediction is pulled toward the reference, more weakly as sampling proceeds. Flat mask, depth map and outputs are measured on this prompt; canvases, band images and curves are illustrative.}
\label{fig:method}
\end{figure*}

\section{Method}
\label{sec:method}

Given a prompt $c$, we aim to generate an image $\hat{x}\in\mathbb{R}^{H\times W\times3}$ with $H, W>512$, without training and with every call of a frozen Looped-DiT at its native resolution $512^2$.
The frozen Looped-DiT (\cref{sec:related}; setup in \cref{sec:exp:setup}) is trained with flow matching on the path $x_t=tx_0+(1-t)\epsilon$, $t\in[0,1]$, $\epsilon\sim\mathcal N(0,\sigma^2I)$, and predicts the clean image $\hat x_0=f_\theta(x_t,c)$, which the sampler turns into the velocity
\begin{equation}
v_t=\frac{\hat x_0-x_t}{\max(1-t,\,\eta)}
\label{eq:velocity}
\end{equation}
where $\eta$ is a small floor; the sampler integrates it with Euler steps and classifier-free guidance~\cite{ho2022cfg}.
Positional encodings tied to the $32\times32$ token grid and quadratic attention rule out running the model on the whole canvas, so we cover it with overlapping native windows.
This raises two problems of \cref{sec:intro}: \emph{layout inconsistency}, since no window sees the scene, and \emph{content-blind computation}, since every window runs the same depth.
To resolve layout inconsistency, a time-aligned reference trajectory provides the composition (\cref{sec:method:cascade}), window sampling turns native windows into one canvas (\cref{sec:method:windows}), and decaying low-pass guidance holds the windows to the reference (\cref{sec:method:guidance}).
To resolve content-blind computation, detail-aware loop allocation sets the depth of each window (\cref{sec:method:loops}).
\cref{fig:method} gives the overview.

\subsection{Time-aligned reference trajectory}
\label{sec:method:cascade}

To resolve layout inconsistency, the composition has to come from outside the windows.
LoopHR takes it from a cascade that doubles the resolution at each stage, from the native resolution up to the target (\cref{fig:method}a).
The first stage is the ordinary native sampler with $T$ steps; for every step $t_i$ it stores the clean prediction $P^{(0)}_i=\hat x_0(x_{t_i})$ after guidance.
These predictions form the \emph{time-aligned reference trajectory}, or \emph{reference} for short.
A cascade stage $s$ doubles the resolution and reuses the trajectory of the previous stage; it starts at an intermediate time $t_s>0$ rather than from pure noise, so that it only has to add the detail the lower resolution cannot represent.

\paragraph{Time-aligned initialization.}
Let $R_{t}=\mathcal U(P^{(s-1)}_{t})$ be the reference prediction at time $t$, upsampled bicubically to the stage's canvas.
A stage samples a coarser time grid than the one before it, so its time steps rarely coincide with stored ones, and $P^{(s-1)}_{t}$ is interpolated linearly in $t$ between the two nearest stored predictions.
We initialize the canvas by mixing the reference with fresh noise at the starting time,
\begin{equation}
x_{t_s}=t_s\,R_{t_s}+(1-t_s)\,\epsilon,\qquad \epsilon\sim\mathcal N(0,\sigma^2 I).
\label{eq:init}
\end{equation}
Using the prediction at $t_s$, instead of the final image of the previous stage, matches the noise level of the canvas: the composition is inherited, while the noise leaves the model free to invent new high-frequency content.
The same trajectory supplies the reference $R_{t_i}$ for the guidance of \cref{sec:method:guidance}.

\subsection{Window sampling}
\label{sec:method:windows}

The reference fixes the composition, but the windows still have to turn the canvas into one sample.
Stepping each window separately would give overlapping regions different trajectories, so windows contribute \emph{predictions}, not updates (\cref{fig:method}b).
At each step, the canvas $x_{t_i}$ is cut into native-size windows $\{C_k\}$ that overlap by half.
The model predicts a clean image $P_{i,k}=f_\theta(C_k x_{t_i},c)$ for every window, and the predictions are blended with a Hann window $w$ into one full-canvas prediction,
\begin{equation}
P_i=\frac{\sum_k C_k^{\top}\!\left(w\odot P_{i,k}\right)}{\sum_k C_k^{\top}w+\delta},
\label{eq:fuse}
\end{equation}
where $\delta$ is a small constant.
The Euler step is then taken once, on the fused canvas; the Hann weight fades each window toward its border, which suppresses visible seams and keeps the canvas in the range the model was trained on (\cref{sec:exp:ablation}).

\subsection{Decaying low-pass guidance}
\label{sec:method:guidance}

The reference sets the starting canvas, but from $t_s$ on each window again sees only its own crop, and the fused prediction can drift from the composition.
We therefore constrain the low frequencies of the fused prediction by the time-aligned reference $R_{t_i}$ and leave the high frequencies to the windows (\cref{fig:method}d):
\begin{equation}
\tilde P_i=P_i+\alpha_i\left[\mathrm{LP}_{\rho_i}(R_{t_i})-\mathrm{LP}_{\rho_i}(P_i)\right],
\label{eq:guide}
\end{equation}
where $\mathrm{LP}_\rho$ is an ideal low-pass filter with cutoff $\rho$ (in cycles per pixel).
The correction leaves the band above $\rho$ of $P_i$ untouched, so it constrains structure without blurring.
The strength decays linearly with time, $\alpha_i=\alpha_0\frac{1-t_i}{1-t_s}$: early steps, which fix the layout, follow the reference, and late steps are free.

\paragraph{Decaying cutoff.}
A constant cutoff forces a compromise.
A high $\rho$ preserves composition but also overwrites texture that the windows have already synthesized, and a low $\rho$ lets the layout drift.
We decay the cutoff within each stage, $\rho_i=\rho_{\mathrm{start}}+(\rho_{\mathrm{end}}-\rho_{\mathrm{start}})\frac{t_i-t_s}{1-t_s}$, so that the reference constrains a wide band while the layout is decided and a narrow band when texture is decided (ablation in \cref{sec:exp:ablation}).

\paragraph{Velocity alignment.}
We also align the step-to-step change of the velocity $\tilde v_i$ computed from $\tilde P_i$ with that of the reference, with a strength $\beta_i$ that decays like $\alpha_i$, which gives the velocity $\hat v_i$.
The canvas is then advanced by one Euler step, $x_{t_{i+1}}=x_{t_i}+(t_{i+1}-t_i)\hat v_i$.

\paragraph{Loop-convergence map.}
The loops also say where the reference itself is uncertain.
Let $h^{r}_t(j)$ be image token $j$ of the native reference after $r$ loops at time $t$.
The relative change of each token between loops two and four,
\begin{equation}
G_i(j)=\frac{\lVert h^{4}_{t_i}(j)-h^{2}_{t_i}(j)\rVert_2}{\lVert h^{2}_{t_i}(j)\rVert_2},
\label{eq:convmap}
\end{equation}
is stored along the native trajectory, interpolated in time like $R_{t_i}$, divided by its maximum over the image, and upsampled bilinearly to the canvas, where it modulates the guidance strength, $\alpha_i(p)=\mathrm{clip}\!\left(\alpha_i[1+\lambda G_i(p)],0,\alpha_{\max}\right)$.
Regions the model was unsure about thus keep a stronger link to the reference, while smooth regions keep more freedom.

\subsection{Detail-aware loop allocation}
\label{sec:method:loops}

The guidance resolves layout inconsistency, but the computation is still content-blind: every window runs all loops with the same prompt.
This spends full depth on windows whose loops have already converged, and a window with nothing to draw may still invent content when it is refined with the whole prompt.
A feed-forward transformer has the depth its architecture gives it; Looped-DiT does not, because its shared blocks can be applied a different number of times for every window and any loop state can be decoded.
We therefore decide for every window whether it is refined at all and, if so, how deep (\cref{fig:method}c).

\paragraph{Flat windows.}
Where the previous stage holds no detail, the reference is already the answer.
We measure detail on the clean prediction of the first cascade stage: the absolute Laplacian of its luminance, averaged over the area of one window stride on the final canvas, gives a map $h$, and the keep mask
\begin{equation}
m=\mathrm{smooth}\!\left(\mathrm{clip}\!\left(\frac{h-\tau}{\tau},\,0,\,1\right)\right)
\label{eq:keep}
\end{equation}
is $0$ where $h<\tau$, $1$ where $h>2\tau$, and soft in between.
In the later stages, the fused prediction is replaced by the reference where the mask is zero, $P_i\leftarrow m\,P_i+(1-m)\,R_{t_i}$, at every step and before the guidance of \cref{eq:guide}, so flat regions follow the reference trajectory and never draw.
The mask is computed once, resized to each canvas, and read from a clean prediction, because on a noisy canvas the residual noise lifts the Laplacian above $\tau$ everywhere and the mask is empty.
The replacement saves no compute, as the model still runs on these windows.
Because the last Euler step of a stage leaves part of the noise in $x$ (\cref{eq:velocity}), the last stage returns $m\,x+(1-m)\,\tilde P$, the canvas where the residual grain reads as texture and the clean prediction where it would read as noise.

\paragraph{Adaptive exit.}
The other windows are given the depth that their loops ask for.
Every window first runs $L_{\min}$ loops.
Its convergence score is the relative change of its image tokens over the last of these loops, a by-product of the forward pass.
The scores are ranked over the whole canvas, and the fraction $q_i$ of windows that changed most continue from their current state to $L_{\max}$ loops; the others are decoded after $L_{\min}$.
The fraction grows within each stage, $q_i=q_{\min}+(q_{\max}-q_{\min})\frac{t_i-t_s}{1-t_s}$: the early steps decide the layout, which the first loops already fix, and the late steps decide the texture, which is what the extra loops add (\cref{fig:depth}).

\section{Experiments}
\label{sec:exp}
\begin{table*}[t]
\centering
\small
\setlength{\tabcolsep}{5pt}
\setlength{\aboverulesep}{0pt}
\setlength{\belowrulesep}{0pt}
\renewcommand{\arraystretch}{1.18}
\resizebox{\textwidth}{!}{%
\begin{tabular}{l l c cccc cccc cc}
\toprule
\rowcolor{tabblue} & & & \multicolumn{4}{c}{$2048\times2048$} & \multicolumn{4}{c}{$4096\times4096$} & \multicolumn{2}{c}{Cost at $4096^2$} \\
\cmidrule(lr){4-7}\cmidrule(lr){8-11}\cmidrule(lr){12-13}
\rowcolor{tabblue} Method & Base model & Train-free & FID$\downarrow$ & P-FID$\downarrow$ & CLIP$\uparrow$ & PickScore$\uparrow$ & FID$\downarrow$ & P-FID$\downarrow$ & CLIP$\uparrow$ & PickScore$\uparrow$ & Time (s)$\downarrow$ & Mem (GiB)$\downarrow$ \\
\midrule
Real images & -- & -- & -- & -- & 33.76 & 22.31 & -- & -- & 33.77 & 22.31 & -- & -- \\
\midrule
\multicolumn{13}{l}{\textit{Baselines}} \\
FLUX.1-Krea-dev, direct & FLUX.1-Krea & \cmark & 138.07 & 53.15 & 34.39 & 23.12 & 175.51 & 116.59 & 31.03 & 20.35 & 201 & 69.5 \\
DyPE~\cite{issachar2025dype} & FLUX.1-Krea & \cmark & 137.50 & \second{50.96} & 34.68 & 23.48 & 149.03 & 72.40 & 34.41 & 22.59 & 204 & 69.5 \\
HiFlow~\cite{bu2025hiflow} & FLUX.1-dev & \cmark & \second{135.13} & 58.95 & 34.18 & 23.36 & \second{136.51} & 65.87 & 34.34 & 23.33 & 154 & 39.8 \\
I-Max~\cite{du2024imax} & FLUX.1-dev & \cmark & 136.19 & 59.82 & 34.26 & 23.41 & 137.69 & 67.63 & 34.29 & 23.28 & 289 & 40.7 \\
SEGA~\cite{rajabi2026sega} & FLUX.1-dev & \cmark & 140.55 & 62.69 & 34.29 & 22.82 & 168.64 & 121.51 & 32.40 & 21.58 & 313 & 38.0 \\
HRDiT~\cite{xue2026hrdit} & FLUX.1-dev & \cmark & \best{134.23} & 58.74 & 34.44 & 23.42 & \best{135.06} & 72.44 & 34.55 & \second{23.44} & 101 & 45.8 \\
ScaleDiff~\cite{koh2026scalediff} & FLUX.1-dev & \cmark & 136.39 & 59.68 & 34.67 & 23.30 & 136.60 & 67.38 & 34.68 & 23.24 & 131 & 36.1 \\
DemoFusion~\cite{du2024demofusion} & SDXL & \cmark & 146.18 & 57.88 & 34.50 & 23.19 & 145.69 & 66.78 & 34.45 & 23.04 & 260 & 11.8 \\
FreeScale~\cite{qiu2025freescale} & SDXL & \cmark & 153.79 & 71.65 & 34.53 & 22.71 & 152.48 & 74.52 & 34.53 & 22.72 & 191 & 13.6 \\
Diffusion-4K~\cite{zhang2025diffusion4k} & FLUX (tuned) & \xmark & 137.24 & 58.81 & 34.29 & 23.17 & 144.71 & 92.67 & 32.86 & 21.63 & \second{44} & 41.0 \\
UltraFlux~\cite{ye2025ultraflux} & FLUX (tuned) & \xmark & 136.53 & 56.49 & 35.13 & \best{23.53} & 136.85 & 60.70 & 35.01 & 23.38 & \second{44} & 41.0 \\
Sana-4K~\cite{xie2025sana} & Sana (4K) & \xmark & 142.96 & 60.21 & \second{35.58} & 23.11 & 143.94 & 60.99 & \second{35.58} & 23.11 & \best{13} & 34.7 \\
\midrule
\multicolumn{13}{l}{\textit{LoopHR (ours) with different base models}} \\
LoopHR & Looped-DiT ($512^2$) & \cmark & 142.34 & 53.12 & 35.25 & 22.82 & 145.62 & 54.07 & 35.22 & 22.76 & 83 & \second{9.4} \\
LoopHR & SDXL & \cmark & 144.82 & 56.86 & 35.08 & 22.99 & 146.13 & 60.69 & 35.09 & 22.92 & 71 & \best{9.2} \\
\rowcolor{tabred} LoopHR & RealVisXL & \cmark & 140.31 & 54.66 & \best{35.72} & \second{23.50} & 141.91 & 55.80 & \best{35.74} & \best{23.47} & 71 & \best{9.2} \\
LoopHR & FLUX.1-dev & \cmark & 135.30 & 53.33 & 34.33 & 23.39 & 137.16 & \second{53.44} & 34.26 & 23.37 & 76 & 33.9 \\
\rowcolor{tabred} LoopHR & FLUX.1-Krea & \cmark & 136.61 & \best{48.37} & 34.75 & 23.41 & 139.85 & \best{47.14} & 34.69 & 23.40 & 75 & 33.9 \\
\bottomrule
\end{tabular}%
}
\caption{Text-to-image generation at 2K and 4K on Aesthetic-4K (195 prompts). P-FID: Patch-FID. Bold: best; underline: second best in each metric column (lower is better for FID, P-FID, time and memory; higher is better for CLIP and PickScore). \emph{LoopHR with different base models}: the base model draws the reference, which LoopHR takes to 2K and 4K with the frozen 258\,M Looped-DiT; in the row ``Looped-DiT ($512^2$)'' Looped-DiT is the only model. The other base models are much larger (12B FLUX variants, 3.5B SDXL). \emph{Cost}: time and peak GPU memory for one $4096^2$ image on one idle GPU (median of repeated runs, model loading excluded), including the reference of the base model. Parameter counts, the split of the time, and the other metrics are in the supplementary material.}
\label{tab:main}
\end{table*}

\begin{figure*}[t]
\centering
\includegraphics[width=\textwidth]{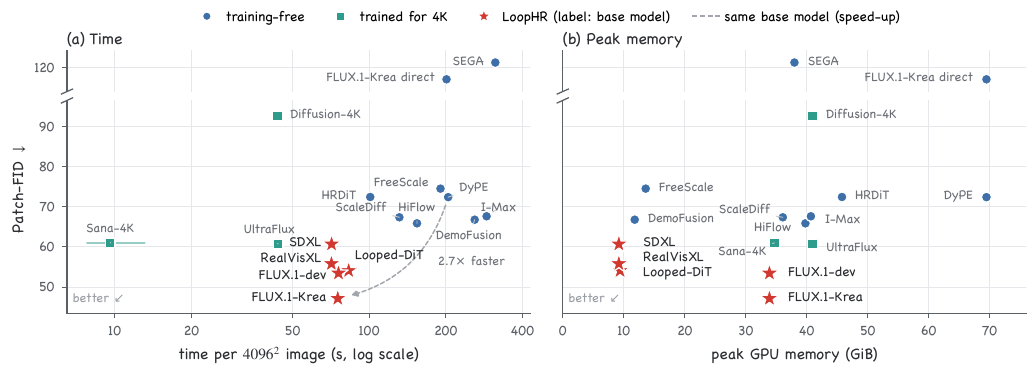}
\caption{\textbf{Quality against cost at 4K.} Patch-FID against (a) the time and (b) the peak GPU memory of one image on one idle GPU (numbers in \cref{tab:main}). Stars are LoopHR, labelled with the base model of the reference; the arrow joins DyPE and LoopHR on the same FLUX.1-Krea base. SEGA and FLUX.1-Krea lie directly above the axis break; the bar of Sana-4K spans its per-prompt times.}
\label{fig:tradeoff}
\end{figure*}

\begin{figure*}[t]
\centering
\includegraphics[width=0.92\textwidth]{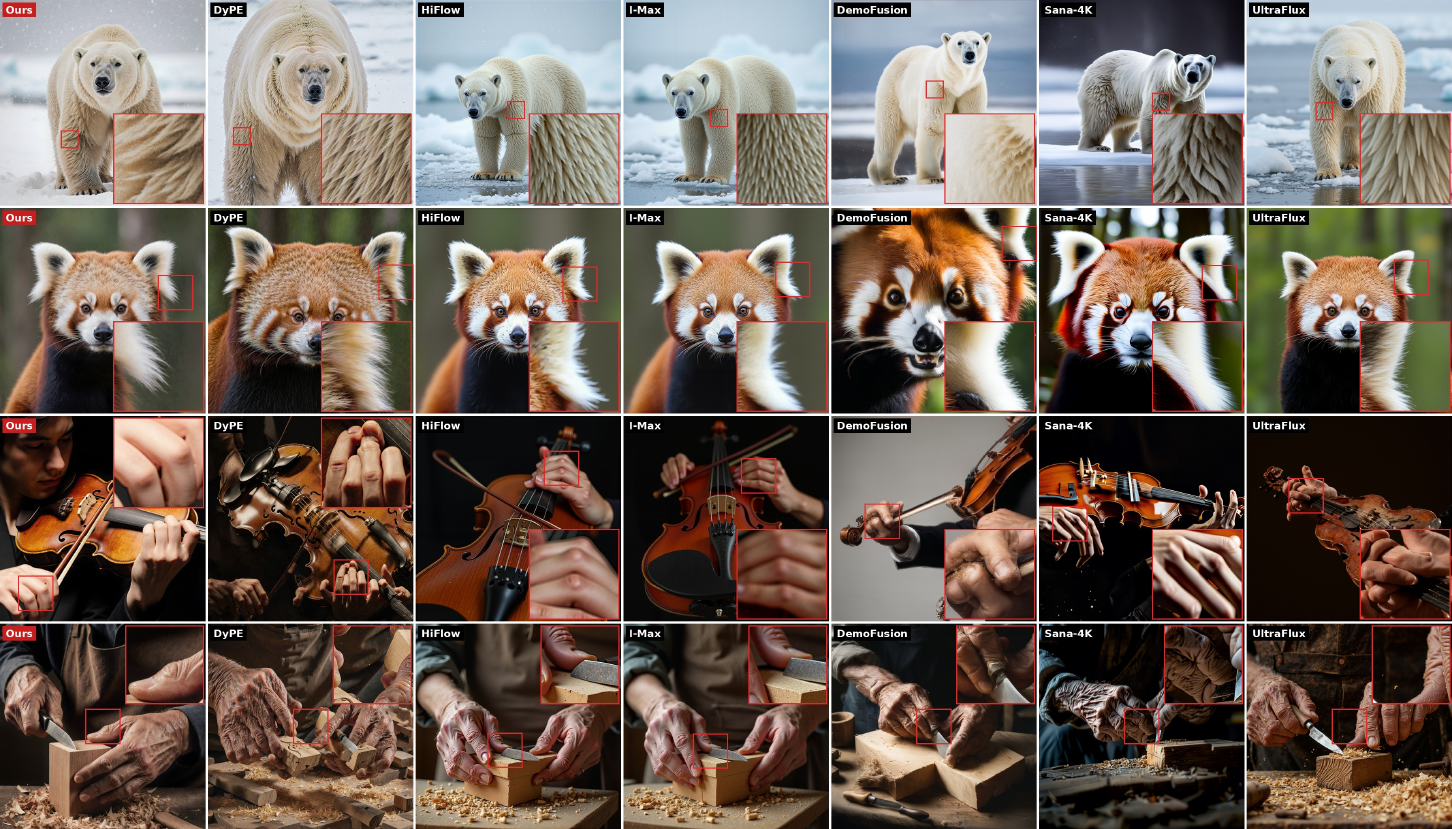}
\caption{Qualitative comparison at 4K against training-free (DyPE, HiFlow, I-Max, DemoFusion) and training-based (Sana-4K, UltraFlux) methods. ``Ours'' is LoopHR on the FLUX.1-Krea reference. The inset magnifies the red region at native pixels and follows the same subject in every cell. The methods use different base models and compositions, so the figure compares texture, not content.}
\label{fig:compare}
\end{figure*}

\subsection{Implementation details}
\label{sec:exp:setup}

\paragraph{Settings.}
All LoopHR results use Looped-DiT B/16~\cite{loopeddit} (258\,M parameters, $L{=}4$ loops, frozen FLAN-T5 text encoder), trained only at $512\times512$.
The native image uses $100$ steps and the three cascade stages $30$, $15$ and $15$, with $L_{\min}{=}2$ and $L_{\max}{=}4$; one setting is shared by all prompts, and the remaining hyperparameters are in the supplementary material.
All timings are measured on one GPU.

\paragraph{Baselines.}
We compare with training-free extrapolation (DyPE~\cite{issachar2025dype}, HiFlow~\cite{bu2025hiflow}, I-Max~\cite{du2024imax}, DemoFusion~\cite{du2024demofusion}, FreeScale~\cite{qiu2025freescale}, SEGA~\cite{rajabi2026sega}, HRDiT~\cite{xue2026hrdit}, ScaleDiff~\cite{koh2026scalediff}) and with models trained at the target resolution (Diffusion-4K~\cite{zhang2025diffusion4k}, UltraFlux~\cite{ye2025ultraflux}, Sana-4K~\cite{xie2025sana}), each with its official code and default settings on its own base model.
As the base models differ, this is a system-level comparison, so we also run LoopHR on the reference image of four larger base models (SDXL, RealVisXL, FLUX.1-dev, FLUX.1-Krea).

\paragraph{Evaluation.}
We use the 195 image--caption pairs of Aesthetic-4K~\cite{zhang2025diffusion4k} with its official evaluation code, and write 2K and 4K for $2048^2$ and $4096^2$.
FID~\cite{heusel2017fid} downsamples every image to $299\times299$ and is nearly blind to high-frequency detail, so our primary metric is Patch-FID, the FID over ten native-size crops per image at the same positions in the real and generated images.
We also report CLIPScore~\cite{hessel2021clipscore} with CLIP ViT-B/16~\cite{radford2021clip} and PickScore~\cite{kirstain2023pickapic}; KID~\cite{binkowski2018kid}, the aesthetic score and the GLCM score~\cite{haralick1973glcm} are in the supplementary material.
Hyperparameters are set on 24 prompts; the other 171 are held out, and results on them alone are in the supplementary material.

\subsection{Comparison with baselines}
\label{sec:exp:main}
\label{sec:exp:quant}

\paragraph{Quantitative comparison.}
\Cref{tab:main} groups the baselines into training-free extrapolation and models trained at the target resolution, and runs LoopHR both with Looped-DiT alone and on the reference of four larger base models.
With Looped-DiT alone, LoopHR has a lower Patch-FID at 4K than every baseline, including the models trained at 4K, with a backbone more than ten times smaller.
The advantage grows with the resolution: at 2K DyPE is still ahead, but at 4K every extrapolation method degrades while LoopHR stays at about the same level.
On a shared base model, LoopHR improves on the corresponding extrapolation method, and on FLUX.1-Krea it reaches the lowest Patch-FID of the table.
FID and PickScore instead follow the base model, which sets the global composition: Looped-DiT alone trails the FLUX.1-dev baselines on both, and the gap closes once LoopHR runs on a FLUX.1-dev reference.
On the 171 prompts held out from tuning, the ranking by Patch-FID is unchanged, and LoopHR with Looped-DiT alone remains ahead of every baseline.

\paragraph{Efficiency.}
LoopHR is faster than every training-free baseline (\cref{fig:tradeoff}), because every network call runs the compact Looped-DiT at its native resolution and the adaptive exit stops converged windows early.
The gain is largest against the extrapolation method of the same base model, which LoopHR uses only to draw the reference; on SDXL, LoopHR is $3.7\times$ faster than DemoFusion.
Without a FLUX reference, LoopHR also has the lowest peak memory of the table.
The models trained at 4K are faster but need about four times the memory, and none of them reaches the Patch-FID of LoopHR with Looped-DiT alone.
All times include the passes spent on flat windows, whose predictions are discarded.

\paragraph{Qualitative comparison.}
\label{sec:exp:qual}
\Cref{fig:compare} shows four prompts that are hard in texture (fur) or in structure (hands holding a violin or a knife), and magnifies the same subject at native pixels in every cell.
DyPE, which runs FLUX on the whole canvas beyond its trained token grid, duplicates structures such as hands and parts of the violin.
HiFlow and I-Max keep the layout of their low-resolution flow but render fur as a regular, repetitive pattern, and DemoFusion smooths it away; among the models trained at 4K, Sana-4K over-sharpens edges and turns skin into deep, high-contrast wrinkles.
LoopHR keeps individual fur strands and wood shavings, and its hands keep one plausible pose: the reference fixes the layout, and the low-pass guidance leaves the high band to the native windows.
Further prompts and baselines are in the supplementary material.

\subsection{Ablation study}
\label{sec:exp:ablation}
\begin{figure}[t]
\centering
\includegraphics[width=\columnwidth]{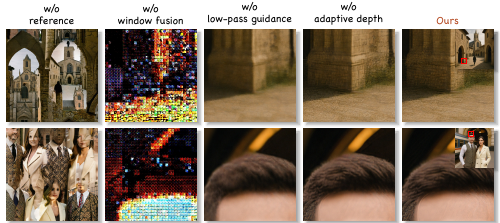}
\caption{Ablation at 4K: the five rows of \cref{tab:abl} on two prompts, as native-size crops ($512^2$ of the $4096^2$ output); the inset of Ours marks the crop on the whole image.}
\label{fig:abl}
\end{figure}

\Cref{fig:abl} and \cref{tab:abl} present the qualitative and quantitative ablation results at 4K, respectively. More ablation studies are reported in the supplementary material.
\begin{table}[t]
\centering
\footnotesize
\setlength{\tabcolsep}{5.2pt}
\setlength{\aboverulesep}{0pt}
\setlength{\belowrulesep}{0pt}
\renewcommand{\arraystretch}{1.18}
\begin{tabular}{l r c c c}
\toprule
\rowcolor{tabblue} Method & P-FID$\downarrow$ & Seam & Comp.$\downarrow$ & CLIP$\uparrow$ \\
\midrule
w/o reference & 147.72 & 1.126 & \best{0.61} & 25.45 \\
w/o window fusion & 219.99 & 1.855 & \second{1.00} & 28.04 \\
w/o LP guidance & 63.29 & \best{1.058} & \second{1.00} & \second{35.11} \\
w/o adaptive depth & \best{53.65} & \second{1.085} & 1.24 & \best{35.22} \\
\midrule
\rowcolor{tabred} Ours & \second{54.07} & \second{1.085} & \second{1.00} & \best{35.22} \\
\bottomrule
\end{tabular}
\caption{Ablation at 4K on 195 prompts. Seam: closest to $1$ is best (real images: $1.063$). Comp.: relative compute. Bold: best; underline: second best in each metric column (Seam is ranked by closeness to 1). “w/o LP guidance” uses full-band reference guidance without low-pass filtering.}
\label{tab:abl}
\end{table}

\begin{figure}[t]
\centering
\includegraphics[width=\columnwidth]{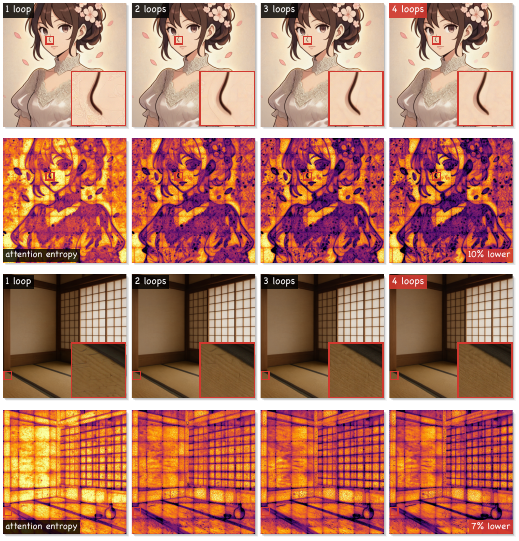}
\caption{\textbf{What the loop depth adds.} 4K outputs of Looped-DiT at a fixed depth of one to four loops, same prompt and seed, with the red region at native pixels. The layout is fixed while the texture sharpens. Heat maps: attention entropy of the looped blocks after one to four passes on the 4-loop output (re-noised to $t{=}0.85$; darker: more selective).}
\label{fig:depth}
\end{figure}

\paragraph{Effectiveness of the layout designs.}
The three designs against layout inconsistency fail in different ways when removed (\cref{tab:abl,fig:abl}).
Without the reference, the windows start from noise, and each draws its own scene, so the canvas fills with small copies of the subject and image quality collapses. This row also removes the flat replacement and the exit, so it measures the cost of removing the reference pipeline rather than the reference alone.
Without window fusion, the overlaps add up, the canvas leaves the range the model was trained on and turns into oversaturated, speckled color, so the Hann-weighted fusion does more than hide seams.
With full-band guidance, the reference imposes its whole spectrum and blurs the stone and the hair: the seams improve, but Patch-FID rises, and the texture statistics fall far below those of real images.

\paragraph{Effectiveness of detail-aware loop allocation.}
Running every window at the maximum depth is on par with Ours (\cref{tab:abl}), and in \cref{fig:abl} the two crops can hardly be told apart, yet full depth costs $1.24\times$ the compute; the allocation thus reaches the quality of full depth at about $80\%$ of its cost.
\Cref{fig:depth} shows what the withheld loops would add.
From one to four loops, the layout of both images stays the same, while the stroke beside the eye and the grain of the tatami settle into clean, consistent texture.
Additional loops therefore refine texture rather than composition, so the exit gives them to more windows as a stage proceeds and the texture is decided.

\section{Conclusion}
\label{sec:conclusion}

We presented LoopHR, a training-free sampler that generates high-resolution images with a frozen Looped-DiT at its native resolution.
A time-aligned reference trajectory and decaying low-pass guidance resolve layout inconsistency by holding windows to one composition while leaving high frequencies free.
Detail-aware loop allocation resolves content-blind computation by letting flat windows follow the reference and reserving full depth for unconverged windows.
On Aesthetic-4K, LoopHR achieves a lower 4K Patch-FID than training-free methods built on far larger backbones, with lower time and memory costs.
However, the final stage dominates the runtime, which makes LoopHR slower than the models trained at 4K (\cref{tab:main}), and semantic errors inherited from the reference are not repaired.
Window-adaptive guidance in the final stage and a learned cutoff schedule are natural next steps.

% TODO (arXiv): acknowledgments, e.g.
% \section*{Acknowledgments}
% This work was supported by ...

\FloatBarrier
{
    \small
    \bibliographystyle{ieeenat_fullname}
    \bibliography{main}
}

\end{document}